\documentclass[pdflatex,iicol,sn-basic,Numbered]{sn-jnl}
\usepackage[T1]{fontenc}
\usepackage{amsmath,amssymb}
\usepackage{graphicx,capt-of}
\ifdefined\pdfminorversion
\fi
\usepackage{booktabs,array}
\usepackage{tikz}
\usepackage{xurl}
\hypersetup{hidelinks,pdftitle={A Big BARK for a TinyDog: Kinematic Instinct for Locomotion and Recovery},pdfauthor={Jordan Dowdy, Nicolas Kosanovic, and Jean Chagas Vaz}}
\ifdefined\pdfsuppressptexinfo
\fi
\begin{document}
\hyphenpenalty=1000\relax
\onecolumn

\title[A Big BARK for a TinyDog]{\shortstack[c]{A Big BARK for a TinyDog:\\[2pt]Kinematic Instinct for Locomotion and Recovery}}
\author[1]{\fnm{Jordan} \sur{Dowdy}}
\author[1]{\fnm{Nicolas} \sur{Kosanovic}}
\author[1]{\fnm{Jean} \sur{Chagas Vaz}}
\affil[1]{\small\orgdiv{Department of Electrical and Computer Engineering},
    \orgname{University of Louisville},
    \orgaddress{\city{Louisville}, \state{KY} \postcode{40208}, \country{USA}}\vspace{-43.3524pt}}
\abstract{
We present BARK (Barlow Alignment and Rank Regularization for Joint Kinematics), a recurrent locomotion policy for TinyDog, a 12 degree-of-freedom quadruped that uses joint position feedback from encoders as its only source of measured robot state. We call the capability it targets \emph{kinematic instinct}: inferring foot contact, body attitude, and ground height from joint-motion history without inertial, force, or exteroceptive sensing. During training, two privileged teachers distill kinematic instinct into representations of interaction history and local terrain. A Gated Recovery Residual (GRR) augments the frozen BARK policy, providing a learned recovery to stand back up. We deployed BARK+GRR on TinyDog's Raspberry Pi Zero 2 W without hardware fine-tuning. Across five starting postures, BARK alone recovered and resumed locomotion in $6$ of $25$ hardware trials, compared with \textbf{$20$ of $25$ successful recovery trials} for BARK+GRR. On hardware velocity tracking performance showed root-mean-square tracking errors $0.113\,\mathrm{m/s}$ , $0.079\,\mathrm{m/s}$, and $0.461\,\mathrm{rad/s}$ in $v_x, v_y,$~and~$\omega_z$. Additionally, experimentation on the policy features showed a learned representation that achieved \textbf{$91.4$\% balanced accuracy} on foot contact, projected gravity with a \textbf{$3.9$\textdegree{} mean angular error}, and ground height beneath the body with a \textbf{$3.6$\,mm mean absolute error}. These results suggest that kinematic instinct is learned from a compact representation of joint-position history, enabling locomotion and recovery. 
}
\maketitle
\vspace{-18pt}
\noindent\begin{minipage}{\textwidth}
    \centering
    \includegraphics[width=\linewidth]{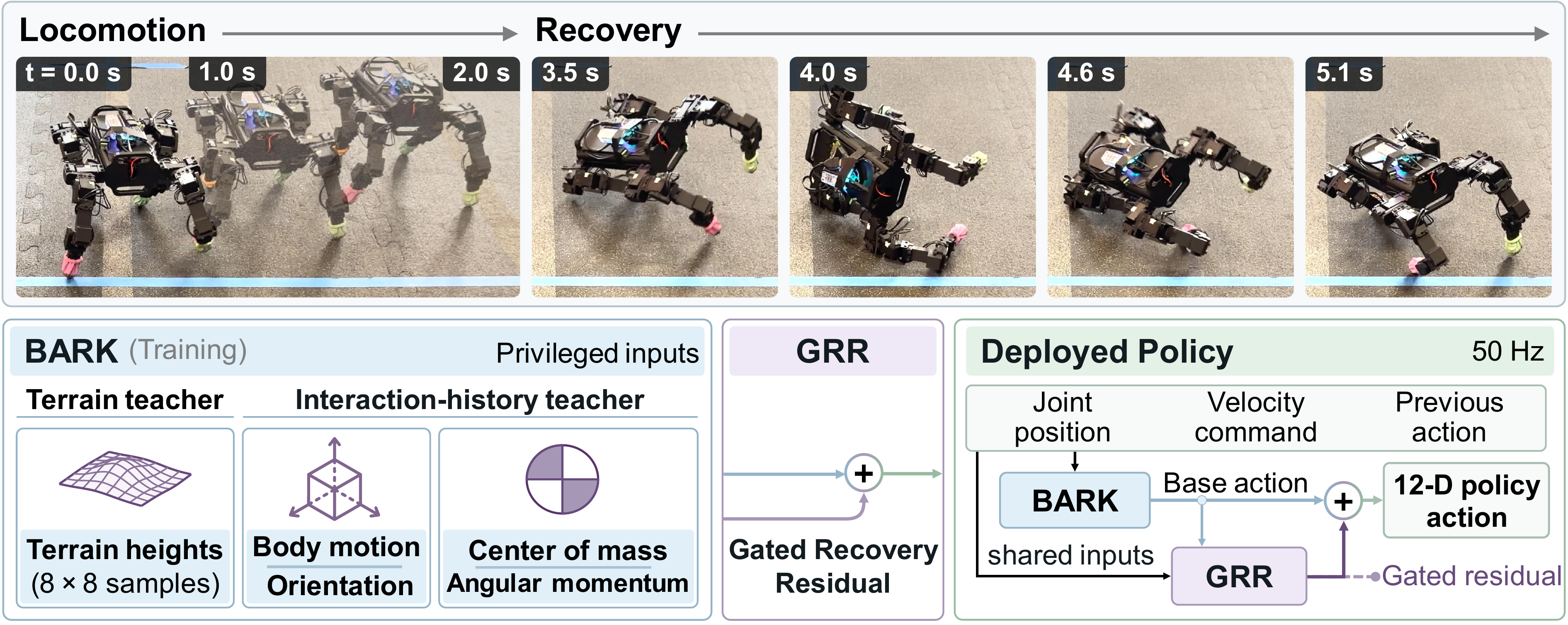}\par
    \captionof{figure}{TinyDog recovering from a fall with BARK+GRR \textbf{without an IMU}. All frames come from one continuous hardware trial filmed with a fixed camera. The diagrams show the privileged inputs used for distillation (blue), our gated recovery residual to help with recovery (purple), and the deployed policy running on hardware (green).}
    \label{fig:teaser}
\end{minipage}\par
\twocolumn
\enlargethispage{2pt}
\section{Introduction}

Reinforcement learning has made it routine to train locomotion policies at scale and transfer them to physical robots~\cite{tan2018simtoreal,hwangbo2019agile,lee2020terrain,rudin2022minutes}; these controllers traditionally rely on an inertial sensor to provide the robot's orientation. However, a policy can learn an orientation representation in its features entirely through joint sensing alone. During joint interactions such as a leg pressing the ground, a foot slipping, or an actuator fault, legged robots exhibit a change in an expected motor response. We use the term \emph{kinematic instinct} for a controller's learned ability to infer unmeasured interaction state, such as foot contact, body attitude, and the height of the ground beneath the body, from the history of its own joint positions and the learned kinematic model, while additionally acting on that inference without inertial, force, or exteroceptive sensing. We ask whether kinematic instinct learned in simulation can carry a compact, tiny quadruped through commanded walking, a fall, and the return to its feet.

TinyDog is a 12-degree-of-freedom (DoF) quadruped robot, using a ROBOTIS XL330-M288-T~\cite{robotis_xl330} for each joint. The policy senses joint position through encoders and estimates joint velocity using an observer based on successive readings. The controller also receives a command signal containing the requested planar velocity and yaw rate, along with its previous action.

In Reinforcement Learning (RL) with an asymmetric actor-critic network, a teacher can provide a learner with privileged signals that might otherwise never be learned during training. One common approach uses longer time horizons for policy observations, helping associate complex features and learn history-based adaptation, enabling the actor to exploit richer observations during training~\cite{pinto2018asymmetric,kumar2021rma}. BARK (Barlow Alignment and Rank Regularization for Joint Kinematics) learns kinematic instinct from two privileged views (Fig.~\ref{fig:teaser}).\footnote{A video demonstration of TinyDog and BARK+GRR is available at \mbox{\url{https://youtu.be/tfHVCugHdEg}}.} One teacher sees the robot's state and contact history, while the other uses local terrain heights. Each teacher is paired with a student that is only provided joint encoder feedback in its observations. A Barlow alignment~\cite{zbontar2021barlow} and a rank-regularized interaction-history teacher shape the features that condition the streaming backbone, while a terrain-height teacher supervises a student that encodes a finite window of joint-derived features. A grouped directional fusion combines the terrain representation with the backbone and feeds it into a policy action head. Barlow alignment~\cite{zbontar2021barlow}, rank-regularized reconstruction, and direct height prediction provide the auxiliary training signals.

BARK+GRR adds a Gated Recovery Residual (GRR) to the frozen walking policy. When the requested planar velocity and yaw rate are effectively zero, and the learned recovery conditions are met, GRR can correct the walking action. For other commands, the base policy supplies the action directly.

We zero-shot transferred BARK+GRR to TinyDog and performed policy inference on a Raspberry Pi Zero 2. With GRR, TinyDog recovered from falls and resumed locomotion in $20$ of the $25$ trials, and $6$ of $25$ with BARK alone. We also measured velocity-tracking performance on hardware in three separate runs. In simulation, on held-out terrain, linear probes, using student features, predicted foot contact with $91.4\%$ balanced accuracy and gravity direction with a mean angular error of $3.9$\textdegree{}. The Student-2 terrain decoder estimated ground height beneath the body with a mean absolute error of $3.6$\,mm, a $75\%$ reduction relative to a constant baseline. A feedback containing only joint positions for control simplifies the sensing requirements of legged mobile service robots, and self-righting can reduce the need for physical intervention after a fall.

\section{Related Work}

\subsection{Learned Locomotion and Recovery}
Actuator modeling, transport delay, and dynamics randomization affect locomotion transfer~\cite{tan2018simtoreal,hwangbo2019agile,lee2020terrain}. Massively parallel simulation supports large-scale training and terrain curricula~\cite{rudin2022minutes}. Learned controllers have been transferred from simulation to hardware for high-speed locomotion and for policies optimized with differentiable contact dynamics~\cite{margolis2024rapid,schwarke2025differentiable}.

On compact hardware, Weddington et al.\ examine actuator delay and feedback noise on Mini Pupper~2~\cite{weddington2026cost}. The $270$\,g MiNI-Q uses continuous-rotation legs and onboard microcontrollers for upright and inverted walking and landing recovery~\cite{floresalvarez2026miniq}. Yang et al.\ unify locomotion and fall recovery on a physical quadruped through a learned mixture of skills~\cite{yang2020mela}. Yang et al.\ also trained fall recovery policies from selected initial postures and demonstrated recovery on physical robots~\cite{yang2023fallrecovery}. TinyDog adds self-righting through a residual that acts only at zero command, while the walking policy stays frozen.

\subsection{Privileged Representations}
Yu et al.\ identified joint position, body orientation, and base velocities as important feedback for locomotion in simulation~\cite{yu2023sensory}. Liu et al.\ trained a controller with sensor masking and retained the body-frame gravity vector in the reduced observation set deployed on hardware~\cite{liu2025masked}. BARK uses a fixed set of encoder-derived measurements and omits the gravity vector at deployment, so body and contact state must come from kinematic instinct learned over their history.

Asymmetric actor--critic learning gives the critic extra simulator state during training~\cite{pinto2018asymmetric}. Rapid Motor Adaptation (RMA) estimates privileged environmental features from recent interactions~\cite{kumar2021rma}. Concurrent Teacher--Student Reinforcement Learning (CTS) trains the teacher and student together~\cite{wang2024cts}. DreamWaQ infers latent terrain information from proprioception~\cite{nahrendra2023dreamwaq}. Concurrent policy and state-estimator training has also been used to estimate base velocity, foot height, and contact probability~\cite{ji2022concurrent}. Qin et al.\ use a terrain-aware teacher to train a recurrent student that modulates a shared gait generator in simulation~\cite{qin2026terrainblind}.

Onboard perception can provide terrain preview. Miki et al.\ fuse perceptual and proprioceptive signals through recurrence~\cite{miki2022perceptive}, JEPLO learns predictive terrain representations from LiDAR~\cite{yuan2026jeplo}, and PROOF learns a proprioceptive fallback for degraded depth inputs~\cite{wang2026proof}. TinyDog assigns simulation-only interaction state and terrain heights to separate teacher--student pairs. At deployment, the terrain student infers terrain features from joint motion during contact, so ground-height estimation becomes part of the policy's kinematic instinct rather than a perceptual input.

\subsection{Distillation and Feature Fusion}
Tang et al.\ fuse encoders for velocity, contact, and predictive features, and Wu et al.\ use a mixture of experts for terrain and command modeling~\cite{tang2026multiencoder,wu2026robogauge}. Barlow Twins aligns paired representations using cross-correlation~\cite{zbontar2021barlow}, and BarlowWalk applies this objective to locomotion with proprioceptive history~\cite{huang2025barlowwalk}. Implicit rank-minimizing autoencoders (IRMAEs) use linear factors to encourage lower-dimensional auxiliary codes, with weight decay added in the IRMAE-WD variant~\cite{jing2020irmae,zeng2024irmaewd}. TinyDog applies these factors to reconstruction and alignment, with nonlinear features supplied directly to the controller.

Gated recurrent units (GRUs) carry state across observations~\cite{cho2014gru}. TinyDog combines streaming recurrence with a finite bidirectional terrain window over available frames. Fusion operates on normalized directions in four groups and draws on the geometry of orthonormal frames~\cite{edelman1998geometry}. Root-mean-square layer normalization (RMSNorm) controls feature scale on the privileged value paths~\cite{zhang2019rmsnorm}.

\section{Methodology}
\begin{figure*}[tp]
    \centering
    \includegraphics[width=\textwidth]{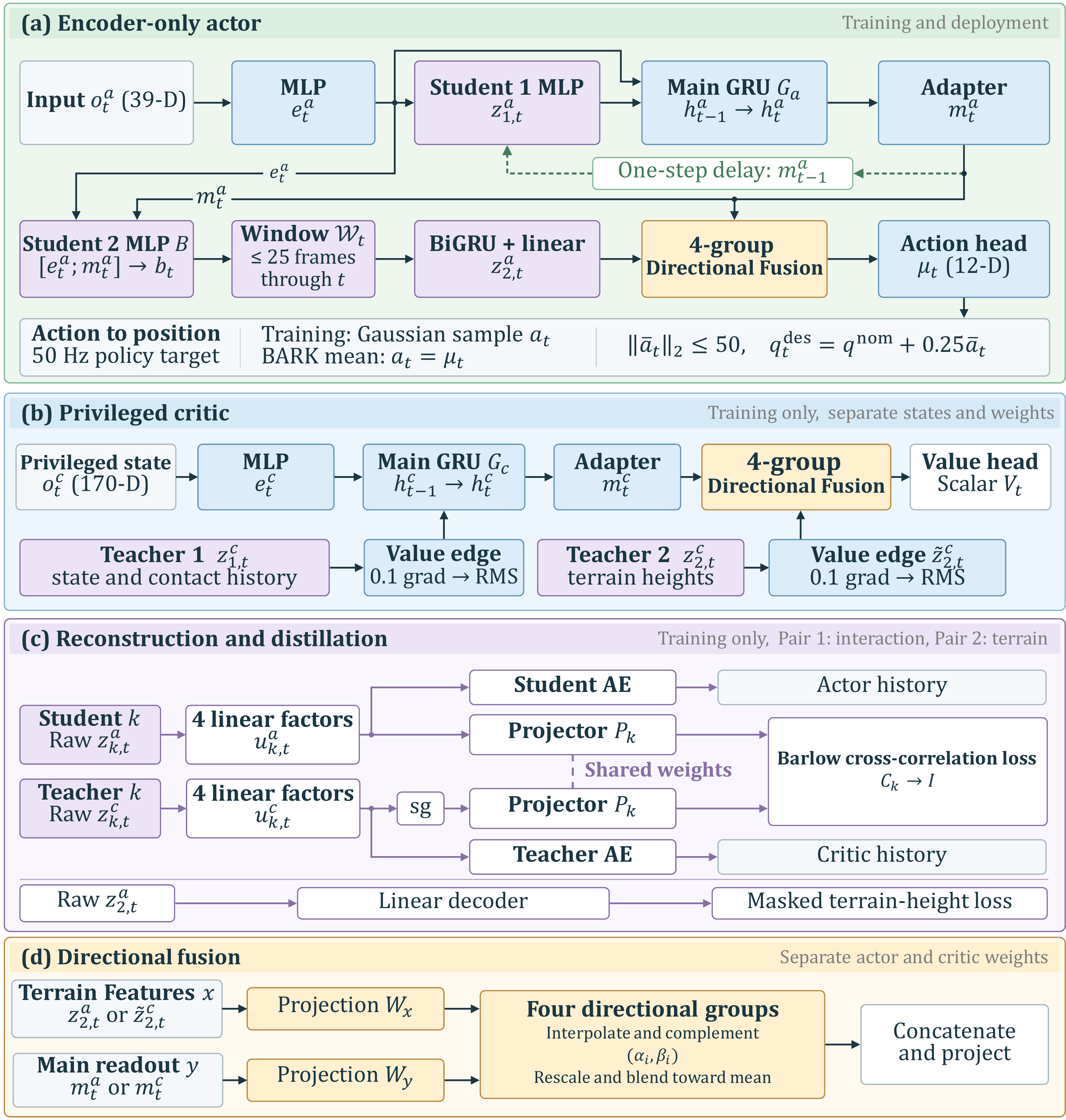}
    \caption{The BARK architecture displaying (a) a joint position feedback only actor, (b) the privileged critic, (c) reconstruction and distillation, and (d) the four-group directional fusion. Parts (b) and (c) are used only during training, while parts (a) and (d) are part of the deployed actor without GRR.}
    \label{fig:architecture}
\end{figure*}

Figure~\ref{fig:architecture} shows the BARK architecture. The two deployed students carry the policy's kinematic instinct: Student~1 for interaction state and Student~2 for local terrain. The locomotion training settings below describe the reference run. We froze the trained BARK actor during GRR training and used it as the base policy for simulation tests and hardware evaluation.

\subsection{Control Formulation and Available Information}
Let $s_t$ denote the underlying robot and environment state, $c_t\in\mathbb{R}^3$ the commanded planar velocity and yaw rate, and $a_t\in\mathbb{R}^{12}$ the policy action. The policy maximizes the expected discounted return
\begin{equation}
    J(\theta)=\mathbb{E}_{\pi_\theta}\!\left[\sum_{t=0}^{\infty}\gamma^t r(s_t,a_t,c_t)\right].
\end{equation}
The deployed observation is
\begin{equation}
    o_t^a=[q_t-q^{\mathrm{nom}};\widehat{\dot q}_t;\tilde c_t;\bar a_{t-1}]\in\mathbb{R}^{39},
\end{equation}
where $\widehat{\dot q}_t$ is the encoder-derived joint velocity, $\tilde c_t$ is the scaled command, and $\bar a_{t-1}$ is the previous action. The native actor uses $\tilde c_t=\operatorname{diag}(1,1,0.5)c_t$. Joint encoders measure $q_t$. Joint velocities are estimated with a second-order observer driven by timestamped encoder positions, using a natural frequency of $23.14\,\mathrm{Hz}$ and a damping ratio of $0.677$.

Table~\ref{tab:app-observations} in Appendix~\ref{app:bark} lists the actor's $39$-D input values and the critic's $170$-D training input values. Teacher-1 receives the ten-frame critic history
\begin{equation}
    H_t^c=\operatorname{cat}(o_{t-9}^c,\ldots,o_t^c)\in\mathbb{R}^{1700}.
\end{equation}
The terrain validity mask identifies valid heights for the terrain losses. Validity masks also exclude undefined contact and ground measurements. Binary flags retain their $0/1$ values, and continuous contact forces use a signed $\log(1+|F|)$ transform.

\subsection{Interaction-State Student and Streaming Recurrence}
An observation encoder first produces $e_t^a=E_a(o_t^a)\in\mathbb{R}^{256}$. Student 1 combines this feature with the previously adapted main-GRU readout:
\begin{align}
    z_{1,t}^a &= S_1([e_t^a;m_{t-1}^a])\in\mathbb{R}^{128},\\
    h_t^a &= G_a([e_t^a;z_{1,t}^a],h_{t-1}^a),\\
    m_t^a &= A_a h_t^a\in\mathbb{R}^{256}.
\end{align}
The actor's single-layer GRU has a $384$-D input and a $256$-D hidden state. Its hidden state and adapted readout persist across inference steps.

Teacher-1 computes $z_{1,t}^c=T_1(H_t^c)\in\mathbb{R}^{128}$. The critic concatenates its own observation features with the RMS-normalized teacher output and uses independent recurrent parameters and state.

\subsection{Terrain Representation from Recent Joint History}
Teacher-2 gives the policy a reference for the support surface. Each stance foot rests on that surface, so the joint configuration that places the feet constrains where the ground lies relative to the body. Teacher-2 encodes a heading-aligned $8\times8$ grid of static terrain spanning $0.60\times0.50\,\mathrm{m}$. For query validity $v_{t,i}$, the root-link-relative input is
\begin{equation}
    d_{t,i}=\begin{cases}
      z_{t,i}^{\mathrm{terrain}}-z_t^{\mathrm{root}},&v_{t,i}=1,\\
      0,&v_{t,i}=0.
    \end{cases}
    \label{eq:height}
\end{equation}
The teacher computes $z_{2,t}^c=T_2(d_t)\in\mathbb{R}^{256}$. The mask excludes invalid measurements from the losses.

Student 2 first combines the current observation and main recurrent features,
\begin{equation}
    b_t=B([e_t^a;m_t^a])\in\mathbb{R}^{256},
\end{equation}
where $B$ has two $256$-unit affine layers with ELU activations. It then applies a one-layer bidirectional gated recurrent unit (BiGRU) to
\begin{equation}
    \mathcal W_t=(b_{t-\ell_t+1},\ldots,b_t),\quad 1\le\ell_t\le25.
\end{equation}
Each direction has $128$ hidden units. A linear map converts their concatenated final states to $z_{2,t}^a\in\mathbb{R}^{256}$. The BiGRU recomputes its state in both directions over the same window of up to $25$ valid frames received since reset. The window ends at the current frame. At a uniform $50$\,Hz cadence, the first and last samples in a full window are $0.48$\,s apart.

Table~\ref{tab:app-network} in Appendix~\ref{app:bark} lists the network dimensions.

\subsection{Loss-Only IRMAE-WD Factorization and Reconstruction}
For role $r\in\{a,c\}$ and pair $k\in\{1,2\}$, the raw encoder feature $z_{k,t}^r$ passes through four bias-free linear factors only in the auxiliary pathway:
\begin{equation}
    u_{k,t}^r=W_{k,4}^r W_{k,3}^r W_{k,2}^r W_{k,1}^r z_{k,t}^r.
\end{equation}
Factors are $128\times128$ for pair 1 and $256\times256$ for pair 2. Following IRMAE and IRMAE-WD~\cite{jing2020irmae,zeng2024irmaewd}, factorization and decay regularize $u_{k,t}^r$. The decoder reconstructs from $u_{k,t}^r$, and the controller consumes the raw feature $z_{k,t}^r$. This placement is deliberate, as reconstruction and alignment gradients reach $z_{k,t}^r$ only through the factor product, acting only on the directions of $z_{k,t}^r$ that the product retains. The controller reads $z_{k,t}^r$ directly but is not limited to those directions.

Teacher-1 reconstructs its $1700$-D privileged history, and Teacher-2 reconstructs $64$ terrain heights. Both students reconstruct their ten received actor frames ($390$ values), including observation corruption, commands, and bounded previous actions. At reset, history padding repeats the first received frame.

For observation histories, we average squared error within each observation term, then average across terms with valid samples. Let $\mathcal G$ be the set of observation terms and let $\mathcal I_g$ contain the batch, time, and feature indices for term $g$. With validity mask $M$, let $\ell_g$ denote the mean squared error for a term with valid entries. The term error and reconstruction loss are
\begin{equation}
    \begin{aligned}
        \ell_g &=
        \frac{\sum_{j\in\mathcal I_g} M_j(\hat x_j-x_j)^2}
             {\sum_{j\in\mathcal I_g} M_j},\\[2pt]
        \mathcal L_{\mathrm{AE}} &=
        \frac{\sum_{g\in\mathcal G_+}\ell_g}
             {\max(1,|\mathcal G_+|)}.
    \end{aligned}
\end{equation}
Here $\mathcal G_+$ contains terms with valid values. Teacher-2 averages squared error over valid heights. Both losses are zero for empty masks. Continuous targets use running statistics updated after optimization. Binary targets and encoder inputs retain their configured representation.

\subsection{Two Asymmetric Barlow Objectives}
Within each pair, the student and teacher share a projector $P_k$ with a $512$-dimensional output. The two pairs use separate projector parameters:
\begin{equation}
    y_{k,t}^a=P_k(u_{k,t}^a),\quad
    y_{k,t}^c=P_k\bigl(\operatorname{sg}(u_{k,t}^c)\bigr).
\end{equation}
The stop-gradient operator $\operatorname{sg}$ blocks alignment gradients to the teacher encoder and its factors. Both views train the projector. Reconstruction and the scaled value path train the teacher.

For a batch of $N$ paired projected features, each coordinate is centered and variance-normalized using
\begin{equation}
    \tilde y_{b,i}^r=
    \frac{y_{b,i}^r-\mu_i^r}{\sqrt{\operatorname{Var}(y_i^r)+10^{-6}}}.
\end{equation}
We use $N$ as the denominator for both variance and cross-covariance. The correlation matrix and loss are
\begin{align}
    C_{ij}^{(k)} &= \frac1N\sum_{b=1}^{N}\tilde y_{k,b,i}^a\tilde y_{k,b,j}^c,\\
    \mathcal L_{\mathrm{BT},k}
    &=\sum_i(1-C_{ii}^{(k)})^2
      +\lambda_{\mathrm{off}}\sum_{i\ne j}(C_{ij}^{(k)})^2,
\end{align}
with $\lambda_{\mathrm{off}}=0.005$. Only examples with all $64$ valid terrain heights enter the second correlation objective; fewer than two eligible examples yield a zero alignment term. Masked terrain reconstruction can still use partially valid examples.

\subsection{Auxiliary Terrain-Height Prediction}
An additional linear decoder predicts terrain height from the raw Student-2 feature,
\begin{equation}
    \hat d_t=W_d z_{2,t}^a+b_d\in\mathbb{R}^{64}.
\end{equation}
Its objective is
\begin{equation}
    \mathcal L_{\mathrm{terrain}} =
    \frac{0.1\sum_{t,i} v_{t,i}(\hat d_{t,i}-d_{t,i})^2}
         {(0.01\,\mathrm{m})^2\max\bigl(1,\sum_{t,i}v_{t,i}\bigr)}.
    \label{eq:terrain-loss}
\end{equation}
A prediction error of $1.0$\,cm yields a squared normalized error of $1.0$ before averaging and weighting.

\subsection{Teacher-to-Critic Normalization and Gradient Coupling}
RMS-normalize both teacher features only when passing them to the value network~\cite{zhang2019rmsnorm}. For $z\in\mathbb{R}^d$,
\begin{equation}
    \operatorname{RMSNorm}(z)=g\odot\frac{z}{\sqrt{d^{-1}\sum_i z_i^2+10^{-6}}},
\end{equation}
with learned gain $g$. Teacher-1 supplies the normalized $128$-D input to the critic GRU; Teacher-2 supplies the normalized $256$-D fusion input. Raw teacher features before RMSNorm continue to drive their factorized codes, autoencoders, and Barlow targets.

The following map scales gradients from the critic's value loss to the teachers
\begin{equation}
    \mathcal E_\eta(z)=\operatorname{sg}(z)+\eta\big(z-\operatorname{sg}(z)\big),\qquad \eta=0.1.
\end{equation}
The map multiplies each teacher's value gradient by $\eta$. The subsequent RMSNorm gains receive the full value gradient.

\subsection{Four-Group Directional Fusion}
The actor fuses raw Student-2 features with $m_t^a$. The critic fuses normalized Teacher-2 features with $m_t^c$. Each uses separate $256\to512$ projections and four $128$-D groups.

Let $r_x=\left\lVert x\right\rVert$ and $r_y=\left\lVert y\right\rVert$ for group inputs $x,y$. Divide by these norms floored at $\epsilon=10^{-6}$ to obtain $\hat x,\hat y$ and compute
\begin{align}
    c&=\operatorname{clip}_{[-1,1]}(\hat x^\top\hat y),
    & n&=\hat y-c\hat x,\\
    \theta&=\operatorname{atan2}(s,c),
    & s&=\left\lVert n\right\rVert.
\end{align}
Set $\theta=0$ for $s=c=0$. Use $S(u)=\sin(u)/u$ with the approximation $1-u^2/6+u^4/120$ for $|u|<0.01$. Then
\begin{align}
    w &= \cos(\alpha\theta)\hat x
          +\frac{\alpha S(\alpha\theta)n}{\max(S(\theta),\epsilon)}
          \notag\\*
      &\quad {}+\frac{\beta(1-c)n}{\max(s,\epsilon)},\\[2pt]
    f_{\mathrm{dir}}
      &= \frac{\max(r_x,\epsilon)+\max(r_y,\epsilon)}
               {2\max(\left\lVert w\right\rVert,\epsilon)}\,w.
\end{align}
Each group learns $\alpha=\operatorname{sigmoid}(\alpha_{\mathrm{raw}})$ for interpolation and $\beta=\operatorname{softplus}(\beta_{\mathrm{raw}})$ for the complement.

The gate blends the directional output with the arithmetic mean. Let $\rho=\min(r_x,r_y)/\max(r_x,r_y,\epsilon)$ and let $\operatorname{sat}$ clip to $[0,1]$. For $\min(r_x,r_y)>\epsilon$, set $\omega=\operatorname{sat}(\rho/0.1)^2\operatorname{sat}((1+c)/0.01)$, and otherwise set $\omega=0$. The output $\omega f_{\mathrm{dir}}+(1-\omega)(x+y)/2$ tends toward the mean for weak or near-antipodal inputs.

The concatenated groups pass through a $512\to512$ projection. Input projections start with orthonormal columns and the output starts with the identity. All projections are trained unconstrained.

\subsection{Joint Optimization and Gradient Routing}
Proximal policy optimization (PPO)~\cite{schulman2017ppo} trains the actor and critic with auxiliary losses:
\begin{equation}
    \begin{aligned}
    \mathcal L &= \mathcal L_{\mathrm{PPO}}
                 +0.005\sum_{k=1}^{2}\mathcal L_{\mathrm{BT},k}\\
               &\quad {}+\sum_{k=1}^{2}
                 \bigl(\mathcal L_{\mathrm{AE},k}^{c}
                       +0.1\mathcal L_{\mathrm{AE},k}^{a}\bigr)
                 +\mathcal L_{\mathrm{terrain}}.
    \end{aligned}
\end{equation}
PPO clips the probability ratio and value change with a threshold of $0.2$. The value and entropy weights are $1.0$ and $0.003$. The discount factor is $\gamma=0.99$, and generalized advantage estimation uses $\lambda=0.95$. Of the five optimizer groups, PPO and both students share a norm-1 gradient clip. Each teacher has its own norm-1 clip. Teacher learning rates are fixed at $3\times10^{-4}$. Student learning rates follow the PPO learning rate up to $3\times10^{-4}$. The PPO learning rate adapts within $[10^{-6},10^{-5}]$ at target KL $0.005$.

The four autoencoder groups use decoupled weight decay $10^{-6}$. A compensated AdamW update~\cite{loshchilov2019adamw} accumulates sub-rounding shrinkage in FP32. The main PPO group uses zero decay.

The reference configuration suppresses the weighted Barlow-2 contribution on the shared actor observation MLP, main GRU, and main adapter. Other objectives retain their gradients through these parameters, and Student-1 and Student-2 encoders and the projector retain their Barlow-2 gradients.

\subsection{Locomotion Training and Joint Targets}
Locomotion training used Isaac Lab $3.0$~\cite{mittal2025isaaclab} with the Newton physics solver. We used a $0.005\,\mathrm{s}$ physics step and updated the policy every four steps ($50\,\mathrm{Hz}$). It uses $2048$ environments, $24$ rollout steps, one PPO epoch, and $16$ minibatches. The $49,152$ samples per update are replayed with detached boundary context and differentiable within-segment recurrence. Streaming hidden state persists across $24$-step training segments. Episode resets clear main hidden state, previous main readout, and terrain-window state for the affected environment. System identification provided the actuator parameters needed to model the Dynamixel XL330 servos correctly, including voltage-dependent torque limits and command delay.

The actor outputs a $12$-dimensional action $a_t$. The controller bounds its magnitude and scales it to obtain joint-position offsets relative to the nominal posture $q^{\mathrm{nom}}$.
\begin{align}
    \bar a_t&=a_t\min\!\left(1,\frac{50}{\max(\left\lVert a_t\right\rVert,\epsilon)}\right),\\*
    q_t^{\mathrm{des}}&=q^{\mathrm{nom}}+0.25\bar a_t.
\end{align}
The bounded action is fed back at the next step. The reference training commands span $\pm0.5\,\mathrm{m/s}$ forward, $\pm0.3\,\mathrm{m/s}$ lateral, and $\pm1.8\,\mathrm{rad/s}$ yaw.

Tables~\ref{tab:app-rewards} and~\ref{tab:app-randomization} in Appendix~\ref{app:bark} summarize the locomotion reward weights and randomization. In the reward table, upper and lower refer to joints $0$ and $1$ (upper) and joint $2$ (lower) of each leg, respectively. Training terrain includes flat and rough ground, obstacles, stairs, and inclines, with joint limits and collisions enabled.

The base inference graph contains the actor observation encoder, both students, the streaming main GRU and adapter, the terrain-window BiGRU, grouped fusion, and the action head. Only the actor runs at deployment. Its state includes the $256$-D main hidden vector, the previous $256$-D readout, up to $25$ terrain feature vectors, and the valid window length.

\subsection{BARK+GRR Deployment}

\subsubsection{Deployed inference}
BARK+GRR combines a frozen BARK actor with a learned zero-command residual. GRR adds no new sensing; it reads the same encoder-only observation and the base action, and so builds recovery on the walking policy's kinematic instinct. The walking actor produces a mean action $\mu_t\in\mathbb{R}^{12}$. A 96-unit residual GRU reads $[o_t^a;\mu_t]$, and a head with two 128-unit ELU layers reads that concatenation and the updated residual hidden state. When $\|\tilde c_t\|_{\infty}\le10^{-6}$, the head predicts $\delta_t\in\mathbb{R}^{12}$ and the actor outputs
\begin{equation}
    a_t=\mu_t+20\tanh(\delta_t/20),
\end{equation}
where $\tanh$ acts elementwise. Above the command threshold, the residual state is cleared and $a_t=\mu_t$. The base recurrent state updates in both cases. The magnitude projection and joint-target scale apply to the combined action.

\subsubsection{Recovery supervision}
We froze the walking actor and trained the $79,916$-parameter residual for $50,000$ supervised updates. The scripted reference interpolated joint-angle keyframes, stabilized a catch pose with feedback, and handed control back to the walking policy after recovery. We converted its desired joint positions to action targets using the nominal-position offset and action scale. We retained successful demonstrations and used dataset aggregation to label states the learner visited. The broader collection used in the final training stage retained $329$ of $512$ reference trials.

For each update, we sampled $16$ recovery and $16$ replay trajectories using $128$-step windows. The loss summed mean squared action errors over valid zero-command frames, with the frozen-policy replay error weighted by five. Replayed standing and walking-to-stop sequences used the frozen walking policy's own action as the target. Reference trajectories supplied labels only during training.

\section{Evaluation}
\begin{figure}[!t]
    \centering
    \includegraphics[width=\columnwidth]{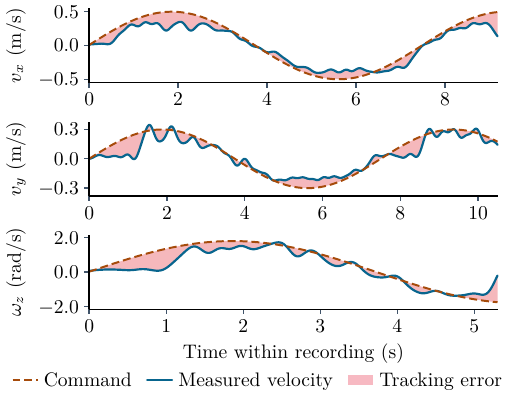}
    \caption{Sinusoidal velocity tracking after sim2real deployment on TinyDog. Each panel shows the measured velocity from an HTC Vive tracker for a different run. The Vive tracker measurements use a $3$ Hz low-pass filter.}\label{fig:sinusoidal_tracking}
\end{figure}

\begin{figure}[!t]
    \centering
    \includegraphics[width=\columnwidth]{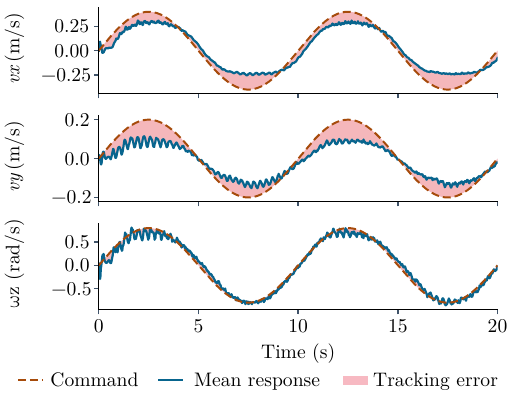}
    \caption{Sinusoidal body-frame velocity tracking in sim using BARK+GRR with TinyDog. Shading marks the gap between the command and the mean response over $24$ trials.}\label{fig:sinusoidal_tracking_sim}
\end{figure}

We probed the policy's learned representations in simulation and determined whether students retain features needed for kinematic instinct. Hardware trials isolate GRR's effect on recovery against BARK alone. We also evaluate BARK+GRR velocity-tracking performance on hardware(Fig.~\ref{fig:sinusoidal_tracking}) and in simulation(Fig.~\ref{fig:sinusoidal_tracking_sim}). Hardware evaluation assesses real-world locomotion, recovery, and adaptability to actuator faults, while runtime diagnostics characterize inference and motor-bus timing.

\begin{figure*}[t]
    \centering
    \begin{tikzpicture}
        \node[anchor=south west,inner sep=0pt,outer sep=0pt] (montage) at (0,0)
            {\includegraphics[width=\textwidth]{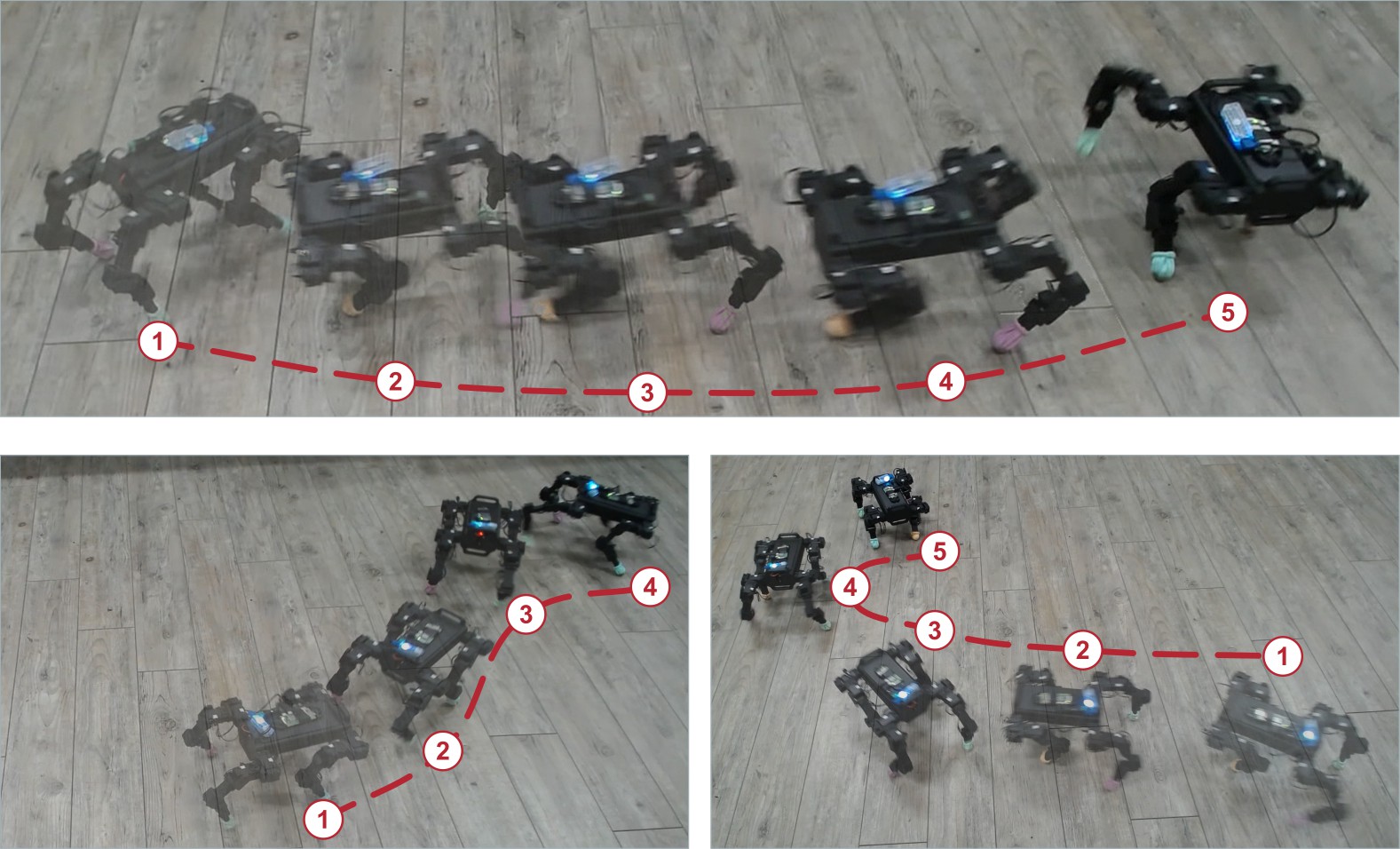}};
        \begin{scope}[x={(montage.south east)},y={(montage.north west)}]
            \node[anchor=south west,inner sep=0pt,outer sep=0pt,yshift=1.1pt,font=\fontsize{8.24bp}{9.4bp}\selectfont\bfseries] at (0,1) {(a)};
            \node[anchor=south west,inner sep=0pt,outer sep=0pt,yshift=1.1pt,font=\fontsize{8.24bp}{9.4bp}\selectfont\bfseries] at (0,0.4640228) {(b)};
            \node[anchor=south west,inner sep=0pt,outer sep=0pt,yshift=1.1pt,font=\fontsize{8.24bp}{9.4bp}\selectfont\bfseries] at (0.5077519,0.4640228) {(c)};
        \end{scope}
    \end{tikzpicture}
    \caption{Open-floor locomotion on TinyDog hardware. (a) Left-to-right walk (6.3\,s). (b) Diagonal walk (5.0\,s). (c) Turning pass (7.7\,s). Times span the first and last frames shown. The dashed curves connect the numbered poses in time order.}
    \label{fig:hardware_locomotion}
\end{figure*}

\subsection{Probing Kinematic Instinct}
To test whether the deployed students recover the quantities that define kinematic instinct, we probed the BARK actor, which serves as the GRR base, without changing policy parameters. In simulation, $256$ robots ran for $30$\,s at $50$\,Hz on the training terrain bank (flat, rough, stairs, slopes) and, separately, on a bank generated from an unseen seed. We sampled commands from the training ranges achieved by the policy, without pushes or observation corruption. We logged every second control step and discarded the first $25$ steps after each reset (as Student-2's BiGRU uses a $25$-control-step window), leaving $184,884$ training and $184,729$ held-out samples for probe training and verification. Only actor-side features entered the estimates; privileged signals served as targets. If student features contain features for kinematic instinct, linear probes should be able to reconstruct the values of relevant states.

\subsubsection{Student-2 terrain probe}
We evaluated the trained terrain decoder (Eq.~\ref{eq:terrain-loss}) on the held-out slope samples, using the RMSE over valid heights. Height RMSE uses the root-relative heights of Eq.~\ref{eq:height}. We also fit a least-squares support plane to each true and predicted patch. Its value at the root gives the ground height under the body, and its normal gives the ground tilt. Combining the normal with the body attitude from the gravity probe gives the body tilt relative to the ground. Relief RMSE measures what the plane leaves unexplained. To test the role of joint history, a parallel Student-2 pass limited the terrain window to $\ell_t\le1$ without changing the executed actions.

\subsubsection{Student-1 interaction state probe}
We fit linear probes from the Student-1 feature $z_{1,t}^a$ on training samples and evaluated them on held-out samples. A ridge probe predicts projected gravity, scored by the angle between the predicted and true directions. A class-balanced logistic probe predicts the four foot-contact flags, scored by balanced accuracy.

\subsubsection{Student probing on slopes}
We replaced the terrain bank with the planar incline terrain used in training, at fixed angles from $2$\textdegree{} to $10$\textdegree{} in $2$\textdegree{} steps, plus a level control. Training inclines span $0$--$30$\textdegree{}, but the terrain curriculum sets how far each robot advances. Each level adds about $3.3$\textdegree{}; most inclines during training were below about $7$\textdegree{}. We therefore tested within that range. We ran two experiments, each with $512$ robots. For drop-in trials, robots started directly on the incline under random commands for $30$\,s, while in walk-in trials, robots started on a $1$\,m level platform used in training and walked at a fixed $0.3$\,m/s command, slightly above the $0.25$\,m/s training range. Robots facing up or down the slope reached the incline after a median of $3.4$\,s. We scored only samples whose measured patch tilt lay near the nominal angle (within $1$\textdegree{} for $2$\textdegree{} inclines and within $2$\textdegree{} otherwise). We fit a ridge probe on even-indexed robots using concatenated Student-1 and Student-2 features and scored it on odd-indexed robots. For each incline and protocol, Table~\ref{tab:slope} gives the probe's median predicted tilt and its mean error in the ground normal, both in degrees, and the percentage of robots that fell.

\subsubsection{Constant baseline}
The constant baseline predicts the training-slope mean for each target. Table~\ref{tab:probe} reports the results. Terrain-height rows give the RMSE of the Student-2 decoder over the height grid, overall and by terrain family. Support-plane rows give mean errors, except for relief, which is an RMSE. Interaction-state rows give the gravity angle error and the foot-contact balanced accuracy of the Student-1 probes. The frame columns limit the terrain window to one frame or allow the full 25 frames. Student-1 has no terrain window, so its probes appear only under the full history. Lower values are better except for foot contact.

\begin{table}[t]
    \centering
    \caption{Probe results on held-out terrain}
    \label{tab:probe}
    \setlength{\tabcolsep}{3pt}
    \begin{tabular*}{\linewidth}{@{}l@{\extracolsep{\fill}}c@{\extracolsep{0pt}\hspace{10pt}}c@{\hspace{10pt}}c@{}}
        \toprule
        & \multicolumn{3}{c}{\textbf{Error vs.\ ground truth}} \\
        \cmidrule(l){2-4}
        & \textbf{Training} & \textbf{1} & \textbf{25} \\
        \textbf{Measure} & \textbf{mean} & \textbf{frame} & \textbf{frames} \\
        \midrule
        \multicolumn{4}{@{}l}{\textit{Terrain height}}\\
        \quad All terrain \textit{(cm)} & 2.37 & 2.00 & 1.38 \\
        \quad Flat \textit{(cm)} & 1.54 & 1.56 & 0.22 \\
        \quad Rough \textit{(cm)} & 1.81 & 1.59 & 0.44 \\
        \quad Stairs \textit{(cm)} & 2.57 & 2.21 & 1.62 \\
        \quad Slopes \textit{(cm)} & 2.69 & 2.18 & 1.74 \\
        \midrule
        \multicolumn{4}{@{}l}{\textit{Support plane}}\\
        \quad Height under body \textit{(cm)} & 1.46 & 1.41 & 0.36 \\
        \quad Ground tilt \textit{(\textdegree)} & 1.74 & 1.76 & 1.71 \\
        \quad Body--ground tilt \textit{(\textdegree)} & 4.07 & 2.24 & 2.24 \\
        \quad Relief \textit{(cm)} & 0.66 & 0.66 & 0.66 \\
        \midrule
        \multicolumn{4}{@{}l}{\textit{Interaction state}}\\
        \quad Gravity direction \textit{(\textdegree)} & 5.97 & -- & 3.91 \\
        \cmidrule(l){1-4}
        \multicolumn{4}{@{}l}{\textit{Accuracy (higher is better)}}\\
        \quad Foot contact \textit{(\%)} & 50.0 & -- & 91.4 \\
        \bottomrule
    \end{tabular*}
    \vspace{-6mm}
\end{table}

\subsubsection{Student probe evaluation}
On held-out terrain, the full window reduced height RMSE from $2.37$\,cm for the constant baseline to $1.38$\,cm. With $\ell_t\le1$, it reached only $2.00$\,cm (Table~\ref{tab:probe}). The gain was largest on flat and rough ground, where error fell from $1.54$ to $0.22$\,cm and from $1.81$ to $0.44$\,cm, respectively. The support-plane fit locates this gain. The full window cut the ground-height error under the body by $75$\%, from $1.46$ to $0.36$\,cm, whereas the one-frame window cut it by only $3$\%. Ground tilt and relief errors did not change. The trained decoder therefore outputs the body height above its support surface from accumulated joint history, but not the slope or relief of that surface. Most held-out ground was nearly level (median slope $0.34$\textdegree{}), so we tested slope separately on planar inclines. Body-to-ground tilt error fell from $4.07$\textdegree{} to $2.24$\textdegree{} in both windowed conditions. This gain comes from the Student-1 attitude estimate, not the terrain window. 

Student-1 features predicted gravity with a mean angular error of $3.91$\textdegree{} (median $2.61$\textdegree{}), compared with $5.97$\textdegree{} for the constant baseline. They predicted foot contact with $91.4$\% balanced accuracy. Student-2 features alone matched these values ($3.92$\textdegree{} and $91.0$\%), likely because Student-2 input includes the main recurrent readout. Concatenating Student-1 and Student-2 features improved both slightly, to $3.66$\textdegree{} and $92.0$\%, and gave a ground-height probe a mean absolute error of $0.42$\,cm, compared with $0.49$\,cm from Student-1 alone. The actor observation contains no inertial or contact sensor, so these estimates come purely from joint kinematics, with students having the needed features for kinematic instinct.

After walking onto an incline, the policy rarely fell: no more than $3$\% of robots fell up to $6$\textdegree{}, and $10$\% at $8$\textdegree{} and $10$\textdegree{} (Table~\ref{tab:slope}). Starting directly on the incline was harder, with $22$\% falls at $6$\textdegree{} and $44$\% at $10$\textdegree{}. After walk-in, the probe's median tilt rose steadily with the incline, from $1.4$\textdegree{} at $2$\textdegree{} to $6.7$\textdegree{} at $10$\textdegree{}, with a mean normal error of $1.0$ to $3.3$\textdegree{}. It recovered about two-thirds of the slope, and drop-in estimates were weaker. Student-2 features alone gave lower error than Student-1 features alone at every angle ($3.5$\textdegree{} vs $4.9$\textdegree{} at $10$\textdegree{} after walk-in). Concatenating Student-1 and Student-2 features yielded even lower values. The terrain window therefore adds slope information beyond the attitude estimate. The trained terrain decoder did not express it, predicting at most $2.4$\textdegree{} of tilt on every incline. On steeper inclines, up to $15$\textdegree, the slope signal extended only modestly beyond it, with a trend toward higher estimates as steepness rose. These results from the additional incline test provide insight that, to some extent, the actor features carry a slope representation.

\begin{table}[t]
    \centering
    \caption{Incline tests within the trained range}
    \label{tab:slope}
    \begin{tabular*}{\linewidth}{@{\extracolsep{\fill}}lccc@{}}
        \toprule
        \textbf{Incline} & \textbf{Probe est.} & \textbf{Error} & \textbf{Falls (\%)} \\
        \midrule
        \multicolumn{4}{@{}c}{\textbf{Drop-in}}\\
        \midrule
        \quad 0\textdegree & 1.4\textdegree & 1.8\textdegree & 8 \\
        \quad 2\textdegree & 1.7\textdegree & 1.9\textdegree & 7 \\
        \quad 4\textdegree & 2.8\textdegree & 2.6\textdegree & 13 \\
        \quad 6\textdegree & 3.6\textdegree & 3.4\textdegree & 22 \\
        \quad 8\textdegree & 4.8\textdegree & 4.7\textdegree & 20 \\
        \quad 10\textdegree & 5.1\textdegree & 6.4\textdegree & 44 \\
        \midrule
        \midrule
        \\
        \multicolumn{4}{@{}c}{\textbf{Walk-in}}\\
        \midrule
        \quad 0\textdegree & 0.7\textdegree & 1.0\textdegree & 2 \\
        \quad 2\textdegree & 1.4\textdegree & 1.2\textdegree & 3 \\
        \quad 4\textdegree & 2.8\textdegree & 1.5\textdegree & 0 \\
        \quad 6\textdegree & 4.2\textdegree & 1.8\textdegree & 0 \\
        \quad 8\textdegree & 5.0\textdegree & 2.7\textdegree & 10 \\
        \quad 10\textdegree & 6.7\textdegree & 3.3\textdegree & 10 \\
        \midrule
        \bottomrule
    \end{tabular*}
\end{table}

\subsubsection{IRMAE-WD student rank}
We computed the singular values of each product of four linear factors in the deployed checkpoint and counted those above $1$\% of the largest singular value. The Student-1 product kept $77$ of $128$ directions, and the Student-2 product kept $42$ of $256$, compared with about $99$ and $197$ for products of untrained factors. On the held-out probe samples, the directions below this threshold held $51$\% of the Student-1 feature variance and $65$\% of the Student-2 feature variance. The controller uses them: it supplied $53$\% of the Student-1 input to the main GRU and $75$\% of the Student-2 input to the fusion projection. Reconstruction and alignment therefore constrain only part of each student feature, and the controller draws on the rest.

\subsection{Sinusoidal Velocity Tracking}
\subsubsection{Simulation performance} BARK+GRR completed all $24$ trials from upright starts on flat ground(Fig.~\ref{fig:sinusoidal_tracking_sim}). In each trial, we updated the body-frame commands at $50$\,Hz over two $10$\,s cycles. The three sinusoidal commands were in phase, with amplitudes of $0.40\,\mathrm{m/s}$ forward, $0.20\,\mathrm{m/s}$ laterally, and $0.80\,\mathrm{rad/s}$ in yaw. The planar command magnitude peaked at $0.45\,\mathrm{m/s}$. At every step, including the first, we compared the applied command with the body velocity at the end of that step.

Across the $24$ trials, the mean $\pm$ SD of the per-trial RMSE was $(0.102\pm0.044)\,\mathrm{m/s}$ for $v_x$, $(0.076\pm0.010)\,\mathrm{m/s}$ for $v_y$, and $(0.246\pm0.076)\,\mathrm{rad/s}$ for $\omega_z$. The fitted response amplitudes averaged $73\%$, $58\%$, and $96\%$ of the respective command amplitudes. Across all samples, planar speed and absolute yaw rate peaked at $0.53\,\mathrm{m/s}$ and $1.73\,\mathrm{rad/s}$, respectively. The corresponding peaks in the mean response across trials were $0.33\,\mathrm{m/s}$ and $0.86\,\mathrm{rad/s}$.

\subsubsection{Hardware performance} We recorded seven runs of BARK+GRR on TinyDog. Three used sinusoidal commands, one run per axis (Fig.~\ref{fig:sinusoidal_tracking}). Each sinusoid had a period of $7.5$\,s. The amplitudes were $0.50\,\mathrm{m/s}$ forward, $0.30\,\mathrm{m/s}$ laterally, and $1.80\,\mathrm{rad/s}$ in yaw. We estimated body-frame velocities using a SteamVR tracker mounted on TinyDog and compared the filtered measurements ($3$\,Hz cutoff) with time-aligned commands at $50$\,Hz.

Over the full $v_x$ and $v_y$ recordings, the RMSE was $0.113\,\mathrm{m/s}$ for $v_x$ ($9.18$\,s) and $0.079\,\mathrm{m/s}$ for $v_y$ ($10.50$\,s). The yaw recording covered $5.30$\,s of the first cycle, with an RMSE of $0.461\,\mathrm{rad/s}$ for $\omega_z$. Each hardware RMSE describes a single run. In order to measure velocity performance accurately, the experiments were run untethered and on battery using TinyDog; however, due to the additional mass added by the tracker and attachment device ($ 200$ g), this takes the total mass of the robot outside the trained range for BARK+GRR, limiting direct comparison with simulation, and the tracker's added mass may have affected locomotion.

\begin{figure*}[t]
    \centering
    \begin{tikzpicture}
        \node[anchor=south west,inner sep=0pt,outer sep=0pt] (recovery) at (0,0)
            {\includegraphics[width=\textwidth]{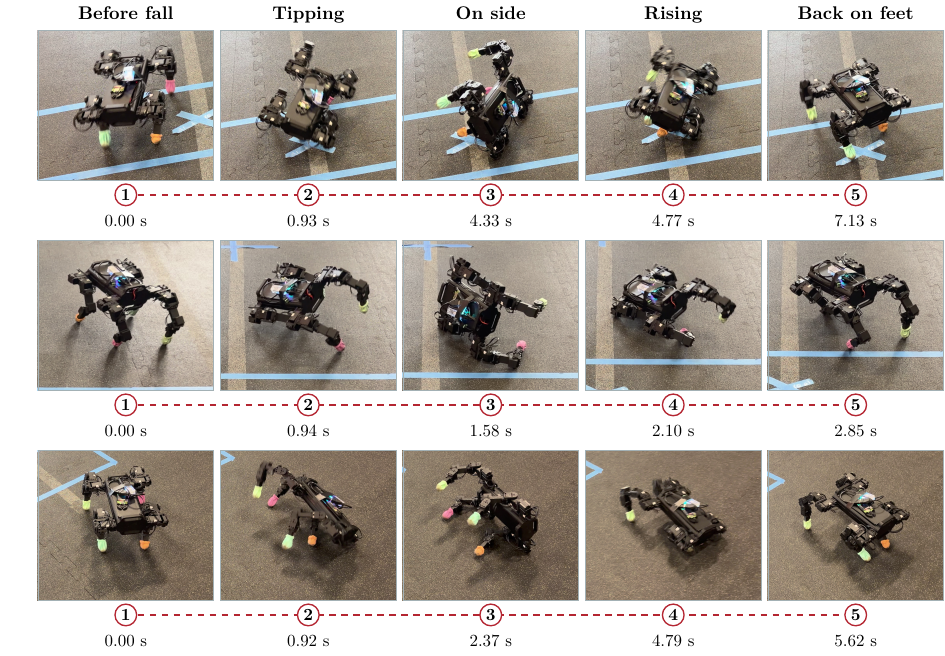}};
        \begin{scope}[x={(recovery.south east)},y={(recovery.north west)}]
            \node[anchor=north west,inner sep=0pt,outer sep=0pt,xshift=.2bp,yshift=-.6bp,font=\fontsize{8.24bp}{9.4bp}\selectfont\bfseries] at (0,0.9542539) {(a)};
            \node[anchor=north west,inner sep=0pt,outer sep=0pt,xshift=.2bp,yshift=-.6bp,font=\fontsize{8.24bp}{9.4bp}\selectfont\bfseries] at (0,0.6339457) {(b)};
            \node[anchor=north west,inner sep=0pt,outer sep=0pt,xshift=.2bp,yshift=-.6bp,font=\fontsize{8.24bp}{9.4bp}\selectfont\bfseries] at (0,0.3136375) {(c)};
        \end{scope}
    \end{tikzpicture}
    \caption{Side-fall recovery on TinyDog hardware. Rows (a)--(c) show separate events during open-floor walking. Times are relative to the first frame in each row.}
    \label{fig:side_fall_recovery}
\end{figure*}
\subsection{Hardware Deployment}
\begin{figure}[t]
    \centering
    \includegraphics[width=\columnwidth]{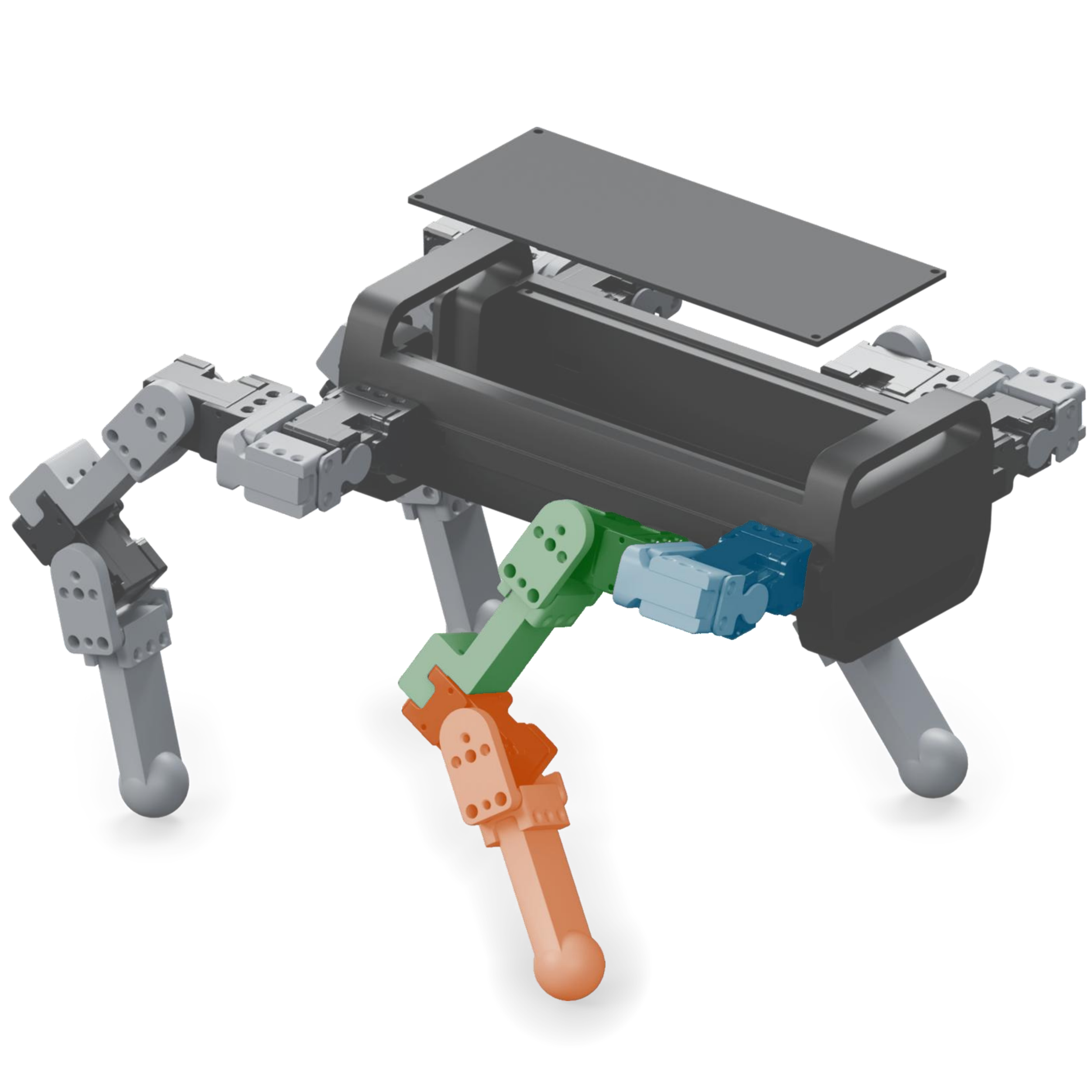}
    \caption{A rendered CAD model of the TinyDog hardware platform. The blue, green, and orange highlighted segments of the leg display the location of the hip, thigh, and calf joints and their linkages, respectively.}
    \label{fig:platform_cad}
\end{figure}

We deployed BARK+GRR on TinyDog (Fig.~\ref{fig:platform_cad}) by zero-shot sim-to-real transfer. The controller runs on a Raspberry Pi Zero 2 W using real-time Linux with PREEMPT\_RT. The native C++ implementation uses FP32 NEON inference and an $8.98$\,MB weight bundle. TinyDog is teleoperated remotely through a web interface, allowing a phone or tablet to serve as a controller that sends command velocities. 

Twelve ROBOTIS XL330-M288-T~\cite{robotis_xl330} actuators use Dynamixel Protocol 2 over U2D2 USB-to-TTL at $2$~Mbit/s. The Pi estimates joint velocity from servo encoder positions. The servos operated in extended position control with firmware gain settings $P=400$, $I=0$, and $D=0$. The controller targeted $200$\,Hz for servo reads and $50$\,Hz for policy updates. Across three recorded hardware sequences, TinyDog traversed the floor and changed heading (Fig.~\ref{fig:hardware_locomotion}). Three additional sequences show TinyDog falling onto its side and returning to its feet without visible assistance (Fig.~\ref{fig:side_fall_recovery}). \href{https://youtu.be/tfHVCugHdEg}{The accompanying video} demonstrates TinyDog's locomotion, terrain traversal, actuator-fault adaptability, and recovery capabilities on physical hardware.

\subsection{Recovery on Hardware}
We tested five starting postures on level flooring, with five attempts per posture. During self-righting, BARK+GRR was active and the motion command was zero. For the two end-supported starts, TinyDog rested without external support on the front or rear end of its chassis. Its forward body axis ($+x$) pointed vertically down when supported on the front end and vertically up when supported on the rear end. We gave TinyDog $15$\,s to return unaided to its nominal upright stance. After a timely recovery, the operator issued a walking command and visually checked for steps. A trial was successful if it met both conditions, and we counted every attempt.

TinyDog met both criteria in $\frac{19}{20}$ side- and end-supported starts and $\frac{1}{5}$ fully inverted starts (Table~\ref{tab:hardware_recovery}). Insufficient actuator torque may have limited recovery in the four failed inverted trials.

\begin{table}[t]
    \centering
    \caption{Hardware recovery by starting posture}
    \label{tab:hardware_recovery}
    \begin{tabular*}{\linewidth}{@{\extracolsep{\fill}}lcc@{}}
        \toprule
        \textbf{Starting posture} & \textbf{BARK} & \textbf{BARK+GRR} \\
        \midrule
        Right side     & 1/5 & 5/5 \\
        Left side      & 0/5 & 4/5 \\
        Front end      & 2/5 & 5/5 \\
        Rear end       & 3/5 & 5/5 \\
        Fully inverted & 0/5 & 1/5 \\
        \midrule
        \textbf{Total} & \textbf{6/25} & \textbf{20/25} \\
        \bottomrule
    \end{tabular*}
\end{table}

\subsection{Adaptability to actuator faults}
TinyDog demonstrated locomotion and fall recovery despite a mechanical failure of the front-right hip actuator (\href{https://youtu.be/tfHVCugHdEg}{see video demonstration}). A broken internal gear train allowed the affected joint to move freely with no perceptible resistance, as demonstrated through manual movement. Upon policy activation, TinyDog shifted its weight toward the front-left leg, which appeared to support most of the body's anterior portion. Despite losing actuation at the affected joint, TinyDog maintained locomotion and recovered from falls. This actuator adaptability behavior emerged without additional
training, policy modification, or explicit actuator fault detection.

\subsection{Runtime Inference and Motor Timing}
\subsubsection{Synthetic-feedback diagnostic} A $600.0$\,s diagnostic used the deployed model, synthetic $200$\,Hz joint feedback, and ordinary scheduling with the motor controller disarmed on the inference device. Of $30,000$ releases, two exceeded the $20.0$\,ms deadline. We recorded $120,000$ synthetic feedback samples over this period. (Table~\ref{tab:compute}).

\begin{table}[t]
    \centering
    \caption{On-device diagnostic with synthetic feedback}
    \label{tab:compute}
    \begin{tabular*}{\linewidth}{@{\extracolsep{\fill}}lr@{}}
        \toprule
        \textbf{Measurement} & \textbf{Observed} \\
        \midrule
        Test duration & 600.0\,s \\
        Scheduled updates & 30,000 \\
        On-time updates & 29,998 \\
        Median release-to-completion latency & 13.97\,ms \\
        99th-percentile latency & 14.83\,ms \\
        Maximum latency & 27.49\,ms \\
        Initial SoC temperature & 40.8\,\textdegree{}C \\
        Peak SoC temperature & 54.8\,\textdegree{}C \\
        \bottomrule
    \end{tabular*}
\end{table}

\subsubsection{Runtime performance on hardware}
In a $120$\,s test with physical encoder feedback and motor torque disabled, the Raspberry Pi Zero 2 W completed all $6{,}000$ policy updates ($50$\,Hz) and $24{,}000$ position reads ($200$\,Hz). Median and maximum release-to-completion latencies were $15.42$ and $18.60$\,ms, respectively. Across five separate active control intervals totaling $202.10$\,s, the controller accepted $9{,}956$ policy updates ($49.26$\,Hz) and completed $40{,}091$ position reads ($198.37$\,Hz).

\section{Conclusion}
We introduced kinematic instinct, the ability to infer foot contact, body attitude, and ground height from joint-motion history alone. We also introduced a policy that achieves kinematic instinct, BARK (Barlow Alignment and Rank Regularization for Joint Kinematics), a recurrent policy that learns from two privileged teachers. Using a Gated Recovery Residual (GRR), we added self-righting ability to the policy. We deployed BARK+GRR on TinyDog without any fine-tuning; it followed velocity commands and recovered from falls. 

With GRR, TinyDog righted itself and resumed walking in $20$ of $25$ hardware trials, compared with $6$ of $25$ for BARK alone. Side and end-supported starts accounted for $13$ of the $14$ additional successes. From a fully inverted start, BARK+GRR succeeded only once in five attempts. In a separate demonstration, TinyDog walked and righted itself despite a broken gear train in the front-right hip actuator, showing adaptability to actuator faults.

On held-out simulated terrain, we found evidence of \emph{kinematic instinct} in both students. Linear probes decoded foot contact, with $91.4\%$ balanced accuracy, and gravity direction with a mean angular error of $3.9$\textdegree{}, from Student-1 features. On the same trajectories, restricting Student-2's terrain window from $25$ frames to one increased the mean absolute error in ground height beneath the body from $3.6$\,mm to $14.1$\,mm. We also validated on hardware, a worst-case performance for velocity-tracking, showing root-mean-square tracking errors on hardware of $0.113\,\mathrm{m/s}$, $0.079\,\mathrm{m/s}$, and $0.461\,\mathrm{rad/s}$ in $v_x, v_y,$~and~$\omega_z$.

Future work for the policy mostly centers around two results found during experimentation. Falls and stalls on steeper inclines reflect both untrained conditions and rising servo saturation, and fully inverted starts remain the main hardware failure. Directly supervising the support plane, including its slope, and probing on hardware are natural next steps.

\bibliography{references}

@misc{robotis_xl330,
  author       = {{ROBOTIS}},
  title        = {{DYNAMIXEL XL330-M288-T}},
  year         = {n.d.},
  howpublished = {{ROBOTIS Docs}. \url{https://docs.robotis.com/docs/dxl/model_reference/x_series/xl_series/xl330-m288/}},
  note         = {{Accessed 17 December 2026}}
}

@inproceedings{tan2018simtoreal,
  author = {Jie Tan and Tingnan Zhang and Erwin Coumans and Atil Iscen and Yunfei Bai and Danijar Hafner and Steven Bohez and Vincent Vanhoucke},
  title = {Sim-to-Real: Learning Agile Locomotion for Quadruped Robots},
  booktitle = {Robotics: Science and Systems},
  year = {2018},
  doi = {10.15607/RSS.2018.XIV.010}
}

@article{hwangbo2019agile,
  author = {Jemin Hwangbo and Joonho Lee and Alexey Dosovitskiy and Dario Bellicoso and Vassilios Tsounis and Vladlen Koltun and Marco Hutter},
  title = {Learning Agile and Dynamic Motor Skills for Legged Robots},
  journal = {Science Robotics},
  volume = {4}, number = {26}, pages = {eaau5872}, year = {2019},
  doi = {10.1126/scirobotics.aau5872}
}

@article{lee2020terrain,
  author = {Joonho Lee and Jemin Hwangbo and Lorenz Wellhausen and Vladlen Koltun and Marco Hutter},
  title = {Learning Quadrupedal Locomotion over Challenging Terrain},
  journal = {Science Robotics},
  volume = {5}, number = {47}, pages = {eabc5986}, year = {2020},
  doi = {10.1126/scirobotics.abc5986}
}

@inproceedings{rudin2022minutes,
  author = {Nikita Rudin and David Hoeller and Philipp Reist and Marco Hutter},
  title = {Learning to Walk in Minutes Using Massively Parallel Deep Reinforcement Learning},
  booktitle = {Proceedings of the 5th Conference on Robot Learning},
  series = {Proceedings of Machine Learning Research},
  volume = {164}, pages = {91--100}, year = {2022},
  url = {https://proceedings.mlr.press/v164/rudin22a.html}
}

@inproceedings{pinto2018asymmetric,
  author = {Lerrel Pinto and Marcin Andrychowicz and Peter Welinder and Wojciech Zaremba and Pieter Abbeel},
  title = {Asymmetric Actor Critic for Image-Based Robot Learning},
  booktitle = {Robotics: Science and Systems}, year = {2018},
  doi = {10.15607/RSS.2018.XIV.008}
}

@inproceedings{kumar2021rma,
  author = {Ashish Kumar and Zipeng Fu and Deepak Pathak and Jitendra Malik},
  title = {{RMA}: Rapid Motor Adaptation for Legged Robots},
  booktitle = {Robotics: Science and Systems}, year = {2021},
  doi = {10.15607/RSS.2021.XVII.011}
}

@inproceedings{nahrendra2023dreamwaq,
  author = {I Made Aswin Nahrendra and Byeongho Yu and Hyun Myung},
  title = {{DreamWaQ}: Learning Robust Quadrupedal Locomotion With Implicit Terrain Imagination via Deep Reinforcement Learning},
  booktitle = {IEEE International Conference on Robotics and Automation},
  pages = {5078--5084}, year = {2023},
  doi = {10.1109/ICRA48891.2023.10161144}
}

@article{miki2022perceptive,
  author = {Takahiro Miki and Joonho Lee and Jemin Hwangbo and Lorenz Wellhausen and Vladlen Koltun and Marco Hutter},
  title = {Learning Robust Perceptive Locomotion for Quadrupedal Robots in the Wild},
  journal = {Science Robotics},
  volume = {7}, number = {62}, pages = {eabk2822}, year = {2022},
  doi = {10.1126/scirobotics.abk2822}
}

@inproceedings{zbontar2021barlow,
  author = {Jure Zbontar and Li Jing and Ishan Misra and Yann LeCun and St{\'e}phane Deny},
  title = {{Barlow Twins}: Self-Supervised Learning via Redundancy Reduction},
  booktitle = {Proceedings of the 38th International Conference on Machine Learning},
  series = {Proceedings of Machine Learning Research},
  volume = {139}, pages = {12310--12320}, year = {2021},
  url = {https://proceedings.mlr.press/v139/zbontar21a.html}
}

@inproceedings{huang2025barlowwalk,
  author = {Haodong Huang and Shilong Sun and Yuanpeng Wang and Chiyao Li and Hailin Huang and Wenfu Xu},
  title = {{BarlowWalk}: Self-Supervised Representation Learning for Legged Robot Terrain-Adaptive Locomotion},
  booktitle = {2025 IEEE-RAS 24th International Conference on Humanoid Robots},
  pages = {906--913}, year = {2025},
  doi = {10.1109/Humanoids65713.2025.11203059}
}

@inproceedings{jing2020irmae,
  author = {Li Jing and Jure Zbontar and Yann LeCun},
  title = {Implicit Rank-Minimizing Autoencoder},
  booktitle = {Advances in Neural Information Processing Systems},
  volume = {33}, year = {2020},
  url = {https://proceedings.neurips.cc/paper/2020/hash/a9078e8653368c9c291ae2f8b74012e7-Abstract.html}
}

@article{zeng2024irmaewd,
  author = {Kevin Zeng and Carlos E. {P{\'e}rez De Jes{\'u}s} and Andrew J. Fox and Michael D. Graham},
  title = {Autoencoders for Discovering Manifold Dimension and Coordinates in Data from Complex Dynamical Systems},
  journal = {Machine Learning: Science and Technology},
  volume = {5}, number = {2}, pages = {025053}, year = {2024},
  doi = {10.1088/2632-2153/ad4ba5}
}

@inproceedings{cho2014gru,
  author = {Kyunghyun Cho and Bart van Merri{\"e}nboer and Caglar Gulcehre and Dzmitry Bahdanau and Fethi Bougares and Holger Schwenk and Yoshua Bengio},
  title = {Learning Phrase Representations Using {RNN} Encoder--Decoder for Statistical Machine Translation},
  booktitle = {Proceedings of the 2014 Conference on Empirical Methods in Natural Language Processing},
  pages = {1724--1734}, year = {2014},
  doi = {10.3115/v1/D14-1179}
}

@inproceedings{zhang2019rmsnorm,
  author = {Biao Zhang and Rico Sennrich},
  title = {Root Mean Square Layer Normalization},
  booktitle = {Advances in Neural Information Processing Systems},
  volume = {32}, year = {2019},
  url = {https://proceedings.neurips.cc/paper/2019/hash/1e8a19426224ca89e83cef47f1e7f53b-Abstract.html}
}

@inproceedings{loshchilov2019adamw,
  author = {Ilya Loshchilov and Frank Hutter},
  title = {Decoupled Weight Decay Regularization},
  booktitle = {International Conference on Learning Representations}, year = {2019},
  url = {https://arxiv.org/abs/1711.05101}
}

@article{edelman1998geometry,
  author = {Alan Edelman and Tom{\'a}s A. Arias and Steven T. Smith},
  title = {The Geometry of Algorithms with Orthogonality Constraints},
  journal = {SIAM Journal on Matrix Analysis and Applications},
  volume = {20}, number = {2}, pages = {303--353}, year = {1998},
  doi = {10.1137/S0895479895290954}
}

@article{yang2020mela,
  author = {Chuanyu Yang and Kai Yuan and Qiuguo Zhu and Wanming Yu and Zhibin Li},
  title = {Multi-Expert Learning of Adaptive Legged Locomotion},
  journal = {Science Robotics}, volume = {5}, number = {49}, pages = {eabb2174}, year = {2020},
  doi = {10.1126/scirobotics.abb2174}
}

@article{wang2024cts,
  author = {Hongxi Wang and Haoxiang Luo and Wei Zhang and Hua Chen},
  title = {{CTS}: Concurrent Teacher-Student Reinforcement Learning for Legged Locomotion},
  journal = {IEEE Robotics and Automation Letters},
  volume = {9}, number = {11}, pages = {9191--9198}, year = {2024},
  doi = {10.1109/LRA.2024.3457379}
}

@article{qin2026terrainblind,
  author = {Rui Qin and Yongbiao Hu and Yaguang Zhu},
  title = {Terrain-Height-Blind Quadrupedal Locomotion Through Privileged Teacher--Student Learning and a Shared Gait-Structured Central Pattern Generator},
  journal = {Biomimetics}, volume = {11}, number = {9}, pages = {677}, year = {2026},
  doi = {10.3390/biomimetics11090677}
}

@inproceedings{wang2026proof,
  author = {Siyuan Wang and Dongjie Zhu and Jinxuan Lu and Wenjun Xu and Jiankun Wang},
  title = {{PROOF}: Perceptive Robustness via Out-of-Distribution Fallback for Legged Locomotion},
  booktitle = {Conference on Robot Learning}, year = {2026},
  url = {https://arxiv.org/abs/2611.18305}
}

@article{tang2026multiencoder,
  author = {Ling Tang and Yibo Zhao and Heyao Wu and Shimin Wei},
  title = {A Hierarchical Multi-Encoder Fusion Architecture for Robust Quadrupedal Locomotion},
  journal = {International Journal of Advanced Robotic Systems}, volume = {23}, number = {4}, year = {2026},
  doi = {10.1177/17298806261477177}
}

@inproceedings{wu2026robogauge,
  author = {Tianyang Wu and Hanwei Guo and Yuhang Wang and Junshu Yang and Xinyang Sui and Jiayi Xie and Xingyu Chen and Zeyang Liu and Xuguang Lan},
  title = {Toward Reliable Sim-to-Real Predictability for {MoE}-Based Robust Quadrupedal Locomotion},
  booktitle = {Robotics: Science and Systems}, year = {2026},
  doi = {10.15607/RSS.2026.XXII.156}
}

@article{margolis2024rapid,
  author = {Gabriel B. Margolis and Ge Yang and Kartik Paigwar and Tao Chen and Pulkit Agrawal},
  title = {Rapid Locomotion via Reinforcement Learning},
  journal = {International Journal of Robotics Research},
  year = {2024}, volume = {43}, number = {4}, pages = {572--587},
  doi = {10.1177/02783649231224053}
}

@inproceedings{schwarke2025differentiable,
  author = {Clemens Schwarke and Victor Klemm and Joshua Bagajo and Jean Pierre Sleiman and Ignat Georgiev and Jesus Tordesillas Torres and Marco Hutter},
  title = {Learning Deployable Locomotion Control via Differentiable Simulation},
  booktitle = {Proceedings of the 9th Conference on Robot Learning},
  series = {Proceedings of Machine Learning Research},
  publisher = {PMLR}, volume = {305}, pages = {3665--3684},
  year = {2025}, url = {https://proceedings.mlr.press/v305/schwarke25a.html}
}

@article{ji2022concurrent,
  author = {Gwanghyeon Ji and Juhyeok Mun and Hyeongjun Kim and Jemin Hwangbo},
  title = {Concurrent Training of a Control Policy and a State Estimator for Dynamic and Robust Legged Locomotion},
  journal = {IEEE Robotics and Automation Letters},
  year = {2022}, volume = {7}, number = {2}, pages = {4630--4637},
  doi = {10.1109/LRA.2022.3151396}
}

@article{yu2023sensory,
  author = {Wanming Yu and Chuanyu Yang and Christopher McGreavy and Eleftherios Triantafyllidis and Guillaume Bellegarda and Milad Shafiee and Auke Jan Ijspeert and Zhibin Li},
  title = {Identifying Important Sensory Feedback for Learning Locomotion Skills},
  journal = {Nature Machine Intelligence},
  year = {2023}, volume = {5}, number = {8}, pages = {919--932},
  doi = {10.1038/s42256-023-00701-w}
}

@inproceedings{liu2025masked,
  author = {Dikai Liu and Tianwei Zhang and Jianxiong Yin and Simon See},
  title = {Masked Sensory-Temporal Attention for Sensor Generalization in Quadruped Locomotion},
  booktitle = {IEEE International Conference on Robotics and Automation (ICRA)},
  year = {2025}, pages = {15980--15986},
  doi = {10.1109/ICRA55743.2025.11128700}
}

@article{yang2023fallrecovery,
  author = {Chuanyu Yang and Can Pu and Guiyang Xin and Jie Zhang and Zhibin Li},
  title = {Learning Complex Motor Skills for Legged Robot Fall Recovery},
  journal = {IEEE Robotics and Automation Letters},
  year = {2023}, volume = {8}, number = {7}, pages = {4307--4314},
  doi = {10.1109/LRA.2023.3281290}
}

@misc{weddington2026cost,
  author = {Javier C. Weddington and Bence P. {\"O}lveczky and Stephen A. Baccus},
  title = {Reinforcement Learning on Cost-Constrained Quadrupedal Hardware},
  howpublished = {arXiv preprint arXiv:2607.26434},
  year = {2026}, doi = {10.48550/arXiv.2607.26434}
}

@misc{floresalvarez2026miniq,
  author = {Flores Alvarez, Arturo and Lintu, Nathan and Hong, Dennis},
  title = {Around the World: Unified Learned Locomotion on a 270 g Continuous-Rotation Quadruped},
  howpublished = {arXiv preprint arXiv:2610.02728},
  year = {2026}, doi = {10.48550/arXiv.2610.02728}
}

@misc{yuan2026jeplo,
  author = {Qihao Yuan and Yixuan Qiu and Ziyu Cao and Ming Cao and Kailai Li},
  title = {{JEPLO}: Joint-Embedding Predictive Learning for {LiDAR}-Based Legged Locomotion},
  howpublished = {arXiv preprint arXiv:2609.15770},
  year = {2026}, doi = {10.48550/arXiv.2609.15770}
}

@misc{schulman2017ppo,
  author = {John Schulman and Filip Wolski and Prafulla Dhariwal and Alec Radford and Oleg Klimov},
  title = {Proximal Policy Optimization Algorithms},
  howpublished = {arXiv preprint arXiv:1707.06347},
  year = {2017}, doi = {10.48550/arXiv.1707.06347}
}

@misc{mittal2025isaaclab,
  title={{Isaac Lab}: A {GPU}-Accelerated Simulation Framework for Multi-Modal Robot Learning},
  author={Mayank Mittal and Pascal Roth and James Tigue and Antoine Richard and Octi Zhang and Peter Du and Antonio Serrano-Mu{\~n}oz and Xinjie Yao and Ren{\'e} Zurbr{\"u}gg and Nikita Rudin and Lukasz Wawrzyniak and Milad Rakhsha and Alain Denzler and Eric Heiden and Ales Borovicka and Ossama Ahmed and Iretiayo Akinola and Abrar Anwar and Mark T. Carlson and Ji Yuan Feng and Animesh Garg and Renato Gasoto and Lionel Gulich and Yijie Guo and M. Gussert and Alex Hansen and Mihir Kulkarni and Chenran Li and Wei Liu and Viktor Makoviychuk and Grzegorz Malczyk and Hammad Mazhar and Masoud Moghani and Adithyavairavan Murali and Michael Noseworthy and Alexander Poddubny and Nathan Ratliff and Welf Rehberg and Clemens Schwarke and Ritvik Singh and James Latham Smith and Bingjie Tang and Ruchik Thaker and Matthew Trepte and Karl Van Wyk and Fangzhou Yu and Alex Millane and Vikram Ramasamy and Remo Steiner and Sangeeta Subramanian and Clemens Volk and CY Chen and Neel Jawale and Ashwin Varghese Kuruttukulam and Michael A. Lin and Ajay Mandlekar and Karsten Patzwaldt and John Welsh and Huihua Zhao and Fatima Anes and Jean-Francois Lafleche and Nicolas Mo{\"e}nne-Loccoz and Soowan Park and Rob Stepinski and Dirk Van Gelder and Chris Amevor and Jan Carius and Jumyung Chang and Anka He Chen and Pablo de Heras Ciechomski and Gilles Daviet and Mohammad Mohajerani and Julia von Muralt and Viktor Reutskyy and Michael Sauter and Simon Schirm and Eric L. Shi and Pierre Terdiman and Kenny Vilella and Tobias Widmer and Gordon Yeoman and Tiffany Chen and Sergey Grizan and Cathy Li and Lotus Li and Connor Smith and Rafael Wiltz and Kostas Alexis and Yan Chang and David Chu and Linxi "Jim" Fan and Farbod Farshidian and Ankur Handa and Spencer Huang and Marco Hutter and Yashraj Narang and Soha Pouya and Shiwei Sheng and Yuke Zhu and Miles Macklin and Adam Moravanszky and Philipp Reist and Yunrong Guo and David Hoeller and Gavriel State},
  howpublished = {arXiv preprint arXiv:2511.04831},
  year={2025},
  doi={10.48550/arXiv.2511.04831}
}

\onecolumn
\raggedbottom
\begin{appendices}
\section{BARK observations, architecture and training}
\label{app:bark}
\renewcommand*{\theHtable}{\thetable}

\noindent
\begin{minipage}[t]{\columnhsize}%
  \vspace{0pt}%
  \centering
  \begin{threeparttable}%
  \tablebodyfont
    \centering
    \captionof{table}{Observation terms and privileged access}\label{tab:app-observations}
    \tablebodyfont
    \setlength{\ht\strutbox}{1.06\ht\strutbox}
    \setlength{\dp\strutbox}{1.06\dp\strutbox}
    \setlength{\tabcolsep}{2pt}
    \begin{tabular*}{\linewidth}{@{\extracolsep{\fill}}>{\raggedright\arraybackslash}p{.62\linewidth}rcc@{}}
        \toprule
        \textbf{Observation term} & \textbf{Dim.} & \textbf{Actor} & \textbf{Critic} \\
        \midrule
        \multicolumn{4}{@{}l}{\textit{Available at deployment}}\\
        Joint positions relative to nominal & 12 & \checkmark & \checkmark \\
        Joint velocities & 12 & \checkmark & \checkmark \\
        Planar velocity and yaw commands & 3 & \checkmark & \checkmark \\
        Previous action & 12 & \checkmark & \checkmark \\
        \midrule
        \multicolumn{4}{@{}l}{\textit{Privileged (training only)}}\\
        Base linear acceleration & 3 & -- & \checkmark \\
        Base linear velocity & 3 & -- & \checkmark \\
        Base angular velocity & 3 & -- & \checkmark \\
        Projected gravity & 3 & -- & \checkmark \\
        Base link center-of-mass offset & 3 & -- & \checkmark \\
        Foot contact & 4 & -- & \checkmark \\
        Foot air time & 4 & -- & \checkmark \\
        Foot height relative to base & 4 & -- & \checkmark \\
        Foot contact forces & 12 & -- & \checkmark \\
        Leg link 1 contact & 4 & -- & \checkmark \\
        Leg link 2 contact & 4 & -- & \checkmark \\
        Trunk contact & 1 & -- & \checkmark \\
        Whole-body center-of-mass position & 3 & -- & \checkmark \\
        Whole-body center-of-mass velocity & 3 & -- & \checkmark \\
        Centroidal angular momentum & 3 & -- & \checkmark \\
        Static contact friction & 4 & -- & \checkmark \\
        Dynamic contact friction & 4 & -- & \checkmark \\
        Friction utilization & 4 & -- & \checkmark \\
        Tangential foot velocity & 12 & -- & \checkmark \\
        Foot-to-ground clearance & 4 & -- & \checkmark \\
        Ground validity flags & 4 & -- & \checkmark \\
        Contact validity flags & 4 & -- & \checkmark \\
        Heading-frame foot positions & 12 & -- & \checkmark \\
        Motor torque limit & 12 & -- & \checkmark \\
        Motor no-load speed & 12 & -- & \checkmark \\
        Supply voltage & 1 & -- & \checkmark \\
        Motor command delay & 1 & -- & \checkmark \\
        \midrule
        \textbf{Actor and critic totals} & & \textbf{39} & \textbf{170} \\
        \midrule
        \multicolumn{4}{@{}l}{\textit{Teacher signals (training only)}}\\
        Teacher-1 critic history & 1700 & -- & -- \\
        Teacher-2 terrain heights & 64 & -- & -- \\
        Terrain validity mask & 64 & -- & -- \\
        \bottomrule
    \end{tabular*}
  \end{threeparttable}%
\end{minipage}\hfill%
\begin{minipage}[t]{\columnhsize}%
  \vspace{0pt}%
  \centering
  \begin{threeparttable}%
  \tablebodyfont
\centering
\captionof{table}{BARK network dimensions}\label{tab:app-network}
\tablebodyfont
\setlength{\tabcolsep}{1.7pt}
\thickmuskip=2mu\relax
\begin{tabular*}{\linewidth}{@{\extracolsep{\fill}}>{\raggedright\arraybackslash}p{.461\linewidth}>{\raggedright\arraybackslash}p{.521\linewidth}@{}}
\toprule
\textbf{Component} & \textbf{Dimensions} \\
\midrule
Actor observation encoder & $39\to256\to256$ \\
Critic observation encoder & $170\to256\to256$ \\
\addlinespace[2pt]
Student-1 & $512\to256\to128\to128$ \\
Teacher-1 & $1700\to256\to128\to128$ \\
Main actor GRU & 384 inputs, 256 hidden units \\
Main critic GRU & 384 inputs, 256 hidden units \\
Main actor adapter & $256\to256$ \\
Main critic adapter & $256\to256$ \\
\addlinespace[2pt]
Teacher-2 & $64\to256\to128\to256$ \\
Student-2 input MLP & $512\to256\to256$ \\
Student-2 BiGRU & 128 hidden units per direction \\
Student-2 output map & $256\to256$ \\
Fusion input projections & Two $256\to512$ maps per role \\
Fusion groups & Four 128-D groups per role \\
Fusion output projection & $512\to512$ per role \\
Actor head & $512\to256\to256\to256\to12$ \\
Value head & $512\to256\to256\to256\to1$ \\
\addlinespace[2pt]
Pair-1 auxiliary projector & $128\to256\to512$ \\
Pair-2 auxiliary projector & $256\to256\to512$ \\
Pair-1 factor stack & Four $128\times128$ linear maps \\
Pair-2 factor stack & Four $256\times256$ linear maps \\
\addlinespace[2pt]
Student-1 AE decoder & $128\to128\to256\to390$ \\
Teacher-1 AE decoder & $128\to128\to256\to1700$ \\
Student-2 AE decoder & $256\to128\to256\to390$ \\
Teacher-2 AE decoder & $256\to128\to256\to64$ \\
Direct terrain decoder & $256\to64$ \\
\bottomrule
\end{tabular*}
  \end{threeparttable}%
\end{minipage}\par

\newpage
\setlength{\topskip}{0pt}

\noindent
\begin{minipage}[t]{\columnhsize}%
  \vspace{0pt}%
  \centering
  \begin{threeparttable}%
  \tablebodyfont
    \centering
    \captionof{table}{Locomotion rewards and penalties}\label{tab:app-rewards}
    \tablebodyfont
    \setlength{\tabcolsep}{2.8pt}
    \begin{tabular*}{\linewidth}{@{\extracolsep{\fill}}lr@{}}
        \toprule
        \textbf{Reward term} & \textbf{Weight} \\
        \midrule
        Planar velocity tracking & $5.0$ \\
        Yaw-rate tracking & $3.5$ \\
        Diagonal gait timing & $7.5$ \\
        Foot air and contact timing & $3.0$ \\
        Foot clearance & $0.5$ \\
        \midrule
        \textbf{Penalty term} & \textbf{Weight} \\
        \midrule
        Action change & $-0.6$ \\
        Action magnitude & $-0.175$ \\
        Base motion & $[-3,-1]$ \\
        Base tilt & $[-3,-1]$ \\
        Motion at zero command & $-3$ \\
        Support slip & $-5$ \\
        Foot force & $-8.45{\times}10^{\textstyle -4}$ \\
        Upper-joint deviation & $-0.65$ \\
        Lower-joint deviation & $-0.50$ \\
        Foot air and contact time variance & $-0.5$ \\
        Base linear acceleration & $-0.0035$ \\
        Upper-joint torque norm & $-0.00912$ \\
        Lower-joint torque norm & $-0.114$ \\
        Upper-joint velocity norm & $-0.01$ \\
        Lower-joint velocity norm & $-0.001$ \\
        Upper-joint acceleration & $-2.5{\times}10^{\textstyle -4}$ \\
        Lower-joint acceleration & $-2.5{\times}10^{\textstyle -5}$ \\
        Joint jerk & $-2.5{\times}10^{\textstyle -6}$ \\
        Joint position soft limit & $-100$ \\
        Joint velocity soft limit & $-100$ \\
        Non-foot leg contact & $-25$ \\
        Trunk contact & $-35$ \\
        Failure termination & $-50$ \\
        \bottomrule
    \end{tabular*}
  \end{threeparttable}%
\end{minipage}\hfill%
\begin{minipage}[t]{\columnhsize}%
  \vspace{0pt}%
  \centering
  \begin{threeparttable}%
  \tablebodyfont
    \centering
    \captionof{table}{Locomotion domain randomization}\label{tab:app-randomization}
    \tablebodyfont
    \setlength{\tabcolsep}{2pt}
    \begin{tabular*}{\linewidth}{@{\extracolsep{\fill}}>{\raggedright\arraybackslash}p{.455\linewidth}>{\raggedright\arraybackslash}p{.52\linewidth}@{}}
        \toprule
        \textbf{Term} & \textbf{Operation and range} \\
        \midrule
        Link mass & Scale by $[0.8,1.2]$ \\
        Base center-of-mass offset & $\pm(10,6,4)$\,mm in $x,y,z$ \\
        Leg center-of-mass offset & $\pm2$\,mm per axis \\
        Static foot friction & $[0.3,1.0]$ \\
        Dynamic foot friction & $[0.3,0.9]$, with $\mu_{\textstyle\mathrm{d}}\le\mu_{\textstyle\mathrm{s}}$ \\
        Firmware P gain & Integer draw in $[200,600]$ \\
        Supply voltage & $[4.0,5.8]$\,V \\
        Motor torque cap & $[0.30,0.58]$ N\,m \\
        Servo friction & Scale by $[0.7,1.5]$ \\
        Servo armature & Scale by $[0.7,1.4]$ \\
        Command delay & 10--40\,ms \\
        \midrule
        \multicolumn{2}{@{}l}{\textit{Reset perturbations}}\\
        Base position & $\pm0.25$\,m in $x,y$ \\
        Base orientation & $\pm0.10$\,rad in roll and pitch, $\pm3.14$\,rad in yaw \\
        Base linear velocity & $\pm0.05$\,m/s per axis \\
        Base angular velocity & $\pm0.15$\,rad/s per axis \\
        Joint position & $\pm0.10$\,rad ($\pm0.524$ for joint 0) \\
        Joint velocity & $\pm0.50$\,rad/s \\
        \midrule
        \multicolumn{2}{@{}l}{\textit{Disturbances and noise}}\\
        Planar velocity pushes & Up to $\pm0.30$\,m/s per axis \\
        Joint position noise & Add uniform $\pm0.03$\,rad \\
        Actuator faults & Timed holds, torque loss, degradation \\
        \bottomrule
    \end{tabular*}
  \end{threeparttable}%
\end{minipage}\par
\end{appendices}
\end{document}